%% file: main.tex
\documentclass[10pt,twocolumn,letterpaper]{article}
\usepackage[pagenumbers]{cvpr}
\input{preamble}
\usepackage{stfloats}
\definecolor{cvprblue}{rgb}{0.21,0.49,0.74}
\usepackage[pagebackref,breaklinks,colorlinks,allcolors=cvprblue]{hyperref}
\def\confName{CVPR}
\def\confYear{2027}
\title{ConsCa: Context-Aware Scale Estimation for Long-Horizon Monocular 3D Reconstruction}
\author{
  Xiaohan Lu \quad Haocheng Tang \quad
  Jiaqi Zhang\thanks{Corresponding author.} \quad
  Chuanmin Jia \quad Siwei Ma\\
  Peking University\\
  {\ttfamily\small \{luxiaohan,hctang\}@stu.pku.edu.cn \quad
  \{jqzhang,cmjia,swma\}@pku.edu.cn}
}
\begin{document}
\maketitle
\input{sections/abstract}
\input{sections/teaser_figure}
\input{sections/introduction}
\input{sections/related_work}
\input{sections/pipeline_figure}
\input{sections/method}
\input{sections/experiments}
\input{sections/conclusion}
\clearpage
\section*{LLM Usage Statement}
The authors lead the research and make the scientific decisions, including study design, method development, experimental planning, and interpretation of results.
OpenAI Codex assisted with literature review, writing, and figure/table scripts. Numerical results retain their experimental or published provenance. The authors are responsible for verifying the final claims.
{\small\bibliographystyle{ieeenat_fullname}\bibliography{references}}
\end{document}

%% file: preamble.tex
\usepackage[T1]{fontenc}
\usepackage{graphicx}
\usepackage{amsmath,amssymb}
\usepackage{booktabs}
\usepackage{multirow}
\usepackage{array}
\usepackage{enumitem}
\usepackage{placeins}
\newcommand{\method}{ConsCa}

\newcommand{\Sim}{\mathrm{Sim}(3)}

\definecolor{partialgray}{gray}{0.55}

%% file: sections/abstract.tex
\begin{abstract}

Scale drift remains a central challenge in long-horizon monocular 3D reconstruction, progressively distorting camera trajectories and scene geometry. Repeated global bundle adjustment (BA) can be costly for optimization-based systems, while streaming feed-forward methods may struggle to maintain a consistent scale reference from compressed or selectively retained historical information. To address these limitations, we introduce ConsCa, which uses context-aware scale estimation to provide a persistent scale reference for local motion optimization. Specifically, a recursive estimator reconciles predictions from a multi-view 3D foundation model (3DFM) across overlapping windows. 
It fuses same-view depth ratios from overlapping windows with sparse metric-depth observations tied to a common scale reference. 
In this recursive fusion, the estimator adapts its temporal scale prior to window overlap. 
It estimates each window's scale while accounting for uncertainty in both historical estimates and current observations, balancing local agreement with persistent scale anchoring.
ConsCa then uses these window scale estimates to derive translation-magnitude constraints from camera centers predicted by the 3DFM. 
Together with relative rotations refined using RGB correspondences, these constraints guide joint optimization of poses and depths in local BA without global trajectory optimization.
The optimized poses and consolidated, scale-aligned depths then support dense point-cloud reconstruction.
Experiments demonstrate that ConsCa achieves the lowest average ATE RMSE on KITTI, VBR, and Kimera-Multi, which include trajectories longer than 1 km, with a 30.9\% reduction relative to the second-best method on VBR. It also achieves the highest F1 scores across the four dense-reconstruction benchmarks in the main comparison.
\end{abstract}

%% file: sections/teaser_figure.tex
\begin{figure}[!t]
\centering
\includegraphics[trim={9.333333bp 501.342794bp 175.000000bp 8.333333bp},clip,width=\columnwidth]{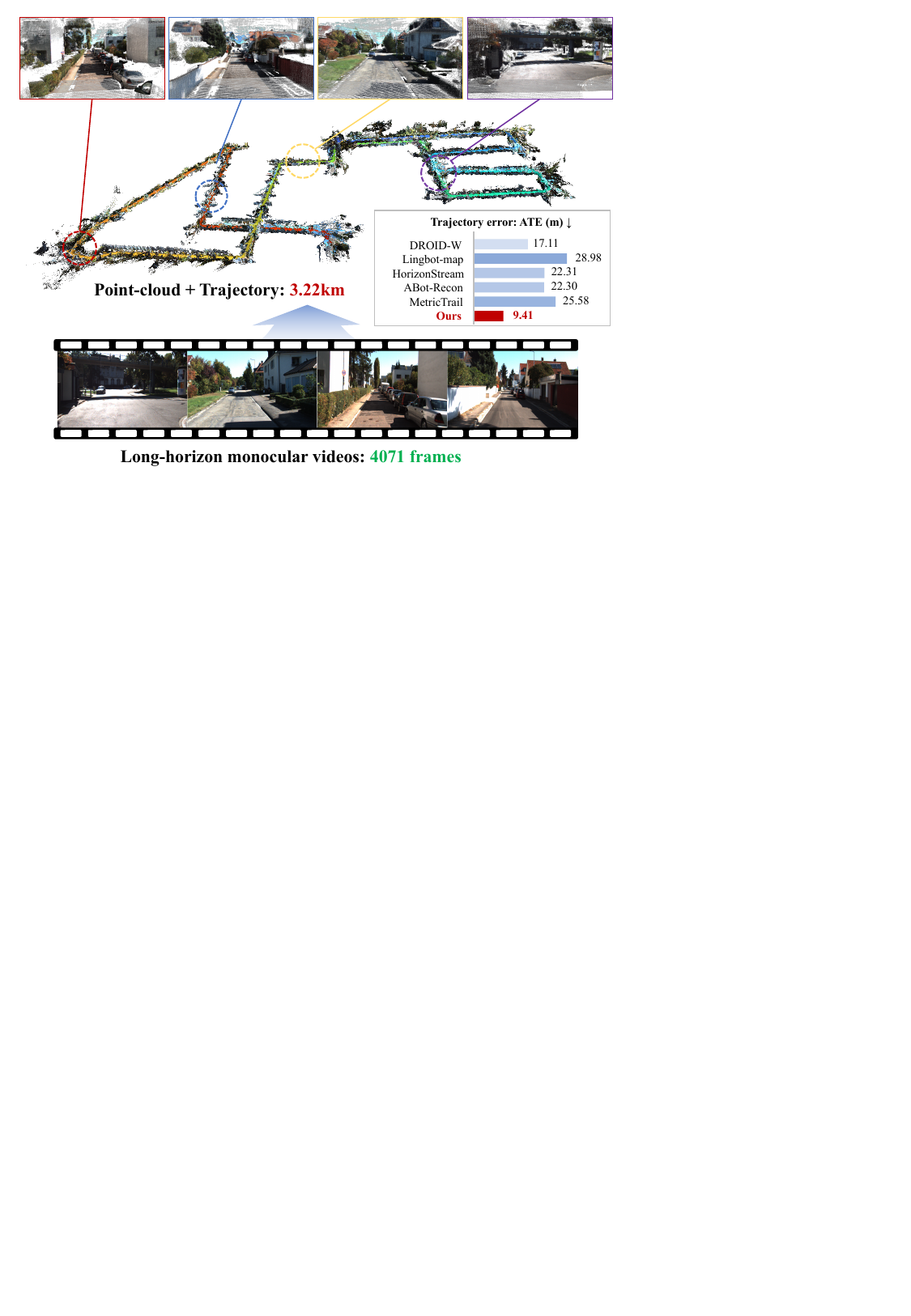}
\caption{\textbf{Long-horizon monocular reconstruction.} \method{} reconstructs kilometer-scale scenes from monocular video. It recovers globally consistent structure and fine geometric details without requiring global trajectory optimization.}
\label{fig:teaser}
\end{figure}

%% file: sections/introduction.tex
\section{Introduction}
Recovering camera motion and scene geometry from long monocular videos is fundamental to large-scale mapping and robotic perception. Although monocular reconstruction is inherently ambiguous up to a global scale~\cite{hartley2004}, variations in scale along a trajectory cannot be corrected by a single global alignment. They instead distort different parts of the trajectory and reconstructed scene by different amounts. A key challenge is therefore to maintain consistent scale over long trajectories.

Recent long-sequence reconstruction methods broadly follow streaming feed-forward or optimization-based approaches. Streaming methods propagate geometric information through learned states or structured context~\cite{cut3r,ttt3r,loger,lingbot,horizonstream}, sometimes with additional geometric correction~\cite{suremap}. Although these designs improve long-range consistency, their predictions remain sensitive to how historical observations are retained and propagated.

Optimization-based SLAM methods~\cite{droid,droidw} refine camera poses and scene geometry using multi-view observations. 
However, local bundle adjustment (BA) alone cannot ensure scale consistency over an entire trajectory, while long-range optimization introduces additional computation. 
To provide additional geometric constraints, MetricTrail~\cite{metrictrail} incorporates monocular metric-depth predictions, whereas M$^3$~\cite{m3} and DASH-SLAM~\cite{dashslam} align successive estimates from multi-view 3D foundation models (3DFMs).
These priors provide useful scale cues, but learned monocular depths retain frame-dependent scale uncertainty~\cite{scalix}, and sequential scale propagation can accumulate estimation errors~\cite{vggtalign}. 
Effectively leveraging these priors over long trajectories requires maintaining a consistent scale reference throughout reconstruction.
This raises a key question: how can geometric priors from pretrained 3DFMs be used to maintain scale consistency over long monocular trajectories without global trajectory optimization?

To address this challenge, we propose ConsCa, which couples context-aware scale estimation with scale-anchored local motion optimization. 
We apply a multi-view 3DFM to overlapping windows of selected keyframes, obtaining local depth and camera-pose predictions.
Our \emph{Contextual Scale Fusion} module combines relative scale observations from shared images with sparse metric-depth observations tied to a common reference. 
It recursively estimates each window's scale, accounting for uncertainty in both historical estimates and current observations while adapting the temporal prior to window overlap. 
This maintains a shared scale reference while reducing reliance on sequential scale propagation alone.
We then align the 3DFM geometry with the SLAM map and derive translation-magnitude constraints from the predicted camera centers. 
Together with RGB-refined relative rotations, these constraints guide joint pose--depth optimization within local BA. 
The optimized poses and consolidated 3DFM and SLAM depths further support dense point-cloud reconstruction, as shown in Fig.~\ref{fig:teaser}.
Experiments demonstrate state-of-the-art trajectory accuracy on kilometer-scale routes and leading dense-reconstruction F1 scores across diverse benchmarks.
Our contributions are threefold:
\begin{itemize}
\item We introduce a context-aware recursive scale estimator that fuses historical estimates with current overlap-based relative-scale and sparse metric-depth observations to maintain cross-window scale consistency.
\item We integrate scale-aligned translation-magnitude constraints and relative rotations refined using RGB correspondences into local BA, enabling scale-anchored local motion optimization.
\item Experiments demonstrate that ConsCa attains state-of-the-art reconstruction performance without additional training. 
ConsCa achieves the lowest average ATE RMSE on five trajectory benchmarks and the highest F1 scores on the four main dense-reconstruction benchmarks. 
\end{itemize}

%% file: sections/related_work.tex
\section{Related Work}
\subsection{Learned Priors for Visual SLAM}
\mbox{DROID-SLAM}~\cite{droid} alternates recurrent correspondence updates with dense BA, while DROID-W~\cite{droidw} estimates per-pixel uncertainty from multi-view feature inconsistency. 
Pretrained geometric models provide complementary priors.
DUSt3R~\cite{dust3r} predicts pairwise pointmaps, MASt3R~\cite{mast3r} adds learned matching descriptors, and MASt3R-SLAM~\cite{mast3rslam} uses MASt3R predictions for tracking, mapping, and global optimization.
S3PO-GS~\cite{s3po} aligns pointmap priors to the current reconstruction, while M$^3$~\cite{m3} augments Pi3X~\cite{pi3} with a trained matching head and optimizes poses in $\mathrm{Sim}(3)$. 
MetricTrail~\cite{metrictrail} initializes and softly constrains patch depths with monocular metric predictions, 
whereas Scalix~\cite{scalix} separates pixel-wise depth uncertainty from frame-wise scale uncertainty in a factor graph. 
SCE-SLAM~\cite{sce} instead propagates scene-coordinate embeddings and constrains BA with coordinates decoded at a canonical scale.
Our method uses pretrained components without additional training.

\subsection{Long-Sequence 3D Reconstruction}
Streaming reconstruction requires retaining useful geometry with bounded temporal context. 
CUT3R~\cite{cut3r} recurrently integrates observations into a persistent state. 
Building on CUT3R, TTT3R~\cite{ttt3r} improves length generalization through confidence-guided state updates without retraining the backbone. 
LoGeR~\cite{loger} combines compressed test-time-training memory with sliding-window attention. 
LingBot-Map~\cite{lingbot} maintains anchor context, a pose-reference window, and trajectory memory; HorizonStream~\cite{horizonstream} combines multi-timescale evidence propagation with metric readout. 
ABot-Recon~\cite{abotrecon} composes locally predicted relative poses and applies temporal rotation refinement.
Furthermore, hybrid systems complement these memory designs with geometric correction. 
SURE-Map~\cite{suremap} uses cross-view uncertainty for local translation refinement and sparse keyframe-window inference for scale recalibration. 
Map2SLAM~\cite{map2slam} treats streaming predictions as observations of an external SLAM state, allowing loop-based trajectory correction. 

\subsection{Cross-Window Scale Consistency}
Multi-view models~\cite{vggt,pi3} jointly predict camera geometry and dense structure, but independent invocations may differ in scale. 
VGGT-SLAM~\cite{vggtslam} aligns VGGT submaps through projective optimization on $\mathrm{SL}(4)$, while VGGT-SLAM~2.0~\cite{vggtslam2} revises the factor graph to reduce high-dimensional drift and planar degeneracy. 
DASH-SLAM~\cite{dashslam} uses shared-anchor depth ratios from a metric multi-view predictor to rescale pose-graph translations and map geometry.
Beyond sequential alignment, VGGT-Align~\cite{vggtalign} uses scene geometric invariants, while fixed-root scale anchoring~\cite{rootanchor} connects new submaps to an initial reconstruction through joint VGGT inference.

These approaches highlight the need to reconcile local cross-window agreement with a persistent scale reference. 
ConsCa addresses this by recursively fusing overlap-based relative-scale observations with sparse metric-depth observations anchored to the first-window scale. 
The estimator adapts the temporal scale prior to window overlap and accounts for uncertainty in both historical estimates and current observations. 
These scale estimates provide a common unit for the motion constraints used in local BA.

%% file: sections/pipeline_figure.tex
\begin{figure*}[t]
\centering
\includegraphics[trim={27.333333bp 611.586711bp 30.986674bp 42.333333bp},clip,width=\textwidth]{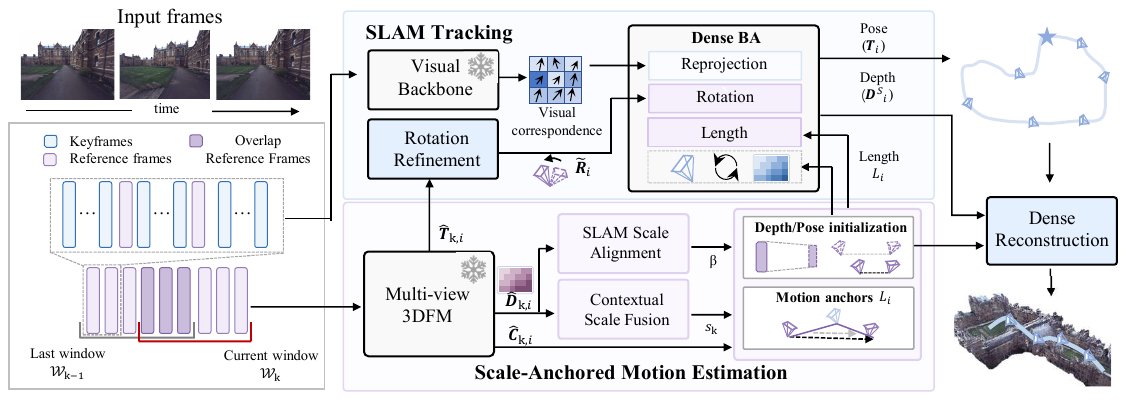}
\caption{\textbf{Overview of \method.} Overlapping reference windows provide 3DFM depths $\widehat D_{k,i}$ and poses $\widehat T_{k,i}$, from which camera centers $\widehat C_{k,i}$ are recovered. Contextual Scale Fusion estimates $s_k$ to align window geometry to the first-window scale, while the fixed depth ratio $\beta$ converts it to SLAM units. The aligned geometry initializes reference poses and depths and supplies length-based motion anchors for dense BA, together with relative rotations refined using RoMa correspondences.}
\label{fig:method}
\end{figure*}

%% file: sections/method.tex
\section{Method}\label{method}\label{sec:method}

Given a monocular RGB sequence, our method jointly estimates camera trajectories and reconstructs scene geometry. 
Building on DROID-W~\cite{droidw}, we integrate scale-aligned geometric priors into dense bundle adjustment (DBA), as shown in Fig.~\ref{fig:method}.
We obtain these 3DFM priors from Pi3X~\cite{pi3}.
To maintain scale consistency across long sequences, we fuse overlap-based and metric-depth scale observations across 3DFM windows. 
The resulting camera poses and cached depths are then used for point-cloud reconstruction.
\subsection{Preliminaries}\label{preliminaries}\label{sec:preliminaries}
We build on DROID-W~\cite{droidw}, which estimates camera poses and dense depth maps through visual tracking and DBA. 
Throughout the paper, poses map scene coordinates to camera coordinates as $x_i=R_iX+t_i$. For keyframe $i$, let $T_i=[R_i,t_i]\in\mathrm{SE}(3)$ denote its pose and $D_i^S$ its depth map. 
The solver represents depth by its reciprocal, $\rho_i^S=1/D_i^S$.
A convolutional gated recurrent unit (GRU) uses correlation features and the current projection to update dense correspondence targets and confidence weights, alternating with DBA~\cite{droid}. The targets and camera intrinsics \(K\) remain fixed within each DBA solve. For pixel \(p\), let \(\bar p=[p^\top,1]^\top\) and let \((R_{ji},t_{ji})\) denote \(T_jT_i^{-1}\). The predicted correspondence is

\begin{equation}
\widehat p_{ij}=\pi\!\left(K\left[R_{ji}K^{-1}\bar p+\rho_i^S(p)t_{ji}\right]\right),
\end{equation}

where \(\pi\) divides homogeneous coordinates by their third component. Given learned targets \(p^*_{ij}\) and effective visual precision matrices \(W_{ij}(p)\), the visual objective is

\begin{equation}
E_{\mathrm{vis}}=\frac12\sum_{(i,j)\in\mathcal E}\sum_p
\left\|p^*_{ij}-\widehat p_{ij}\right\|_{W_{ij}(p)}^2,
\end{equation}

with \(\|r\|_W^2=r^\top Wr\) and visual edge set \(\mathcal E\). 
The graph adds proximity-based visual edges for incoming keyframes and retires aged factors, retaining nearby inactive factors as constraints. 
To incorporate 3DFM priors, we select a subset of keyframes as reference frames and organize them into overlapping windows. 
For each reference frame $i$ in window $k$, the 3DFM provides camera-local depth $\widehat D_{k,i}$ and pose $\widehat T_{k,i}=[\widehat R_{k,i},\widehat t_{k,i}]$ relative to the window's coordinate system.
\subsection{Contextual Scale Fusion}\label{contextual-scale-fusion}\label{sec:window}

\textbf{Complementary scale observations.} Let \(\mathcal W_k\) be the reference-frame set of window \(k\). Here, context denotes the reference images jointly processed in one 3DFM inference and their overlap across adjacent windows. Predictions within each window share a common scale, which may vary across windows. As illustrated in Fig.~\ref{fig:context-scale}, we estimate \(s_k>0\) to align each window to the scale of the first window, fixing \(s_0=1\) and defining \(\ell_k=\log s_k\). For shared reference frames \(\mathcal O_k=\mathcal W_{k-1}\cap\mathcal W_k\), the same pixel depicts the same scene point. Its two depth predictions should therefore agree after scale alignment. We estimate their relative scale using

\begin{equation}
d_k=\operatorname*{med}_{i\in\mathcal O_k}\operatorname*{med}_{p\in V^d_{k,i}}
\log\frac{\widehat D_{k-1,i}(p)}{\widehat D_{k,i}(p)}.
\end{equation}

Thus \(d_k\) is a noisy observation of \(\ell_k-\ell_{k-1}\), rather than an exact equality. The set \(V^d_{k,i}\) requires positive, finite depth and 3DFM confidence above the corresponding imagewise median in both windows. Comparing identical pixels separates scene-depth variation from variation in the 3DFM's predicted scale. However, accumulating only adjacent-window ratios also accumulates their estimation errors. We therefore add an observation tied to a common scale reference instead of relying solely on this chain.

On three selected shared reference frames \(\mathcal S_k\subseteq\mathcal O_k\), Metric3D v2~\cite{metric3d} supplies metric depths \(M_i\). Their log ratios yield

\begin{equation}
\begin{gathered}
g_k=\operatorname*{med}_{i\in\mathcal S_k}\operatorname*{med}_{p\in V^M_{k,i}}
\log\frac{M_i(p)}{\widehat D_{k,i}(p)},\qquad
z_k=\log c+g_k.
\end{gathered}
\end{equation}

The Metric3D-to-3DFM depth ratio is evaluated over \(V^M_{k,i}\), which requires valid depths from both sources and 3DFM confidence above its imagewise median; it does not use a Metric3D confidence map. We initialize the bridge as \(c=\exp(-g_0)\), computing \(g_0\) from first-window predictions on the shared reference frames of the first transition. This bridge converts metric-depth units to the first-window reference scale, so \(z_k\) observes \(\ell_k\) even without overlap with window zero. It remains fixed between accepted focal updates, which compensate it as described below. The resulting common scale is not necessarily metrically calibrated.

\input{sections/context_scale_figure}

\textbf{Reliability-aware observations.} We assign observation variances \(R_{d,k}\) and \(R_{M,k}\) from robust log-ratio dispersion, augmented by RGB-modulated spatial jackknife sensitivity~\cite{efron} for the metric observation and a numerical floor for both; the appendix gives the full estimators.

\textbf{Context-aware recursion.} We jointly estimate two successive log-scale states, \(x_k=[\ell_{k-1},\ell_k]^\top\), retaining uncertainty in the preceding window. Given its saved estimate \(\widehat\ell_{k-1}\) and variance \(P_{k-1}\), we predict

\begin{equation}
\widehat x_k^-=\begin{bmatrix}\widehat\ell_{k-1}\\\phi_k\widehat\ell_{k-1}\end{bmatrix}.
\end{equation}

Here \(\phi_k\) is the normalized overlap rate of the two reference-frame sets; for equal-sized windows it is the fraction of shared reference frames. It controls persistence of the previous scale toward the first-window baseline. The prediction covariance \(C_k^-\) propagates \(P_{k-1}\) with an empirical process variance. With \(H_d=[-1,1]\) and \(H_M=[0,1]\), fusion is expressed as

\begin{equation}
\begin{aligned}
\widehat x_k^+=\arg\min_x\;&\|x-\widehat x_k^-\|_{(C_k^-)^{-1}}^2\\
&+\frac{(d_k-H_dx)^2}{R_{d,k}}+\frac{(z_k-H_Mx)^2}{R_{M,k}}.
\end{aligned}
\end{equation}

This is a two-variable weighted least-squares problem in \textbf{log scale}, not a trajectory optimization. The first term preserves the prediction in directions of high confidence; the other terms fit the relative and common-reference observations. We solve it by two closed-form Kalman updates~\cite{kalman1960}, first with \(d_k\) and then \(z_k\), using Joseph-form covariance updates~\cite{bucy}. Let \(C_k^+\) be the resulting posterior covariance. Only the current-window component is retained: \(\widehat\ell_k=(\widehat x_k^+)_2\), \(P_k=(C_k^+)_{22}\), and \(s_k=\exp(\widehat\ell_k)\). Previously emitted window scales are unchanged.

\subsection{Scale-Anchored Motion Estimation}\label{scale-anchored-motion-estimation}\label{sec:rotation}

\textbf{Aligning 3DFM geometry with SLAM.} The aligned 3DFM depth \(s_k\widehat D_{k,i}\) uses the first-window scale, which can still differ from the SLAM scale. After warm-up, we estimate their ratio from valid depths of optimized reference frames:

\begin{equation}
\beta=\exp\!\left[\operatorname*{med}_i\operatorname*{med}_p
\log\frac{s_{k(i)}\widehat D_{k(i),i}(p)}{D_i^S(p)}\right],
\end{equation}

where \(k(i)\) identifies the window supplying the prediction for reference frame \(i\). Thus \(\beta\) measures aligned 3DFM depth relative to SLAM depth, and \(1/\beta\) converts between these units. Estimation requires sufficient optimized reference frames and motion spanning several reference-frame intervals; RGB evidence of pure rotation suppresses initialization. With \(\beta\) fixed, we express 3DFM depth in SLAM units as

\begin{equation}
D^M_{k,i}(p)=\frac{s_k}{\beta}\widehat D_{k,i}(p).
\end{equation}

Here the superscript \(M\) denotes the converted 3DFM prediction, distinct from Metric3D depth \(M_i\). The same multiplier converts 3DFM translations, while rotations are unchanged. These depths and scale-converted relative poses initialize new reference frames; other keyframes retain the baseline initialization. The initialized depths remain variables of the visual objective; no separate 3DFM depth penalty is added to DBA.

\textbf{Motion anchors.} For a reference-frame pair \(e=(a,b)\) observed in window \(k(e)\), the 3DFM and SLAM camera centers are \(\widehat C_{k,i}=-\widehat R_{k,i}^\top\widehat t_{k,i}\) and \(C_i=-R_i^\top t_i\), respectively. The target displacement length and residual are

\begin{equation}
\begin{gathered}
L_e=\frac{s_{k(e)}}{\beta}\|\widehat C_{k(e),b}-\widehat C_{k(e),a}\|,\\
r_e^L=\frac{\|C_b-C_a\|-L_e}{L_e}.
\end{gathered}
\end{equation}

We constrain both consecutive reference frames and non-overlapping longer-span pairs, whose endpoints are five reference-frame intervals apart (with a shorter terminal span when needed). The latter constrain net displacement across a longer temporal span, rather than the sum of intermediate step lengths. RGB pure-rotation evidence suppresses degenerate length constraints. For each valid edge group \(\mathcal G\), \(E_L^{\mathcal G}=(2|\mathcal G|\sigma_L^2)^{-1}\sum_{e\in\mathcal G}(r_e^L)^2\), with \(\sigma_L=0.05\).

RoMa~\cite{roma} correspondences refine relative rotations. A window-level fit jointly estimates a shared log-focal multiplier and per-edge rotation corrections, treating translation directions as auxiliary variables. Spatial two-fold validation conservatively shrinks the accepted correction. Let \(\widetilde R_e\in\mathrm{SO}(3)\) denote the accepted refined relative-rotation measurement from camera \(a\) to camera \(b\), distinct from the current DBA estimate \(R_bR_a^\top\). We form

\begin{equation}
\begin{gathered}
r_e^R=\operatorname{Log}\!\left(\widetilde R_e^\top R_bR_a^\top\right)^\vee,\\
E_R=\tfrac12(r^R)^\top\Sigma_R^{-1}r^R.
\end{gathered}
\end{equation}

The vector \(r^R\) stacks angular residuals. We weight them by an empirical angular covariance \(\Sigma_R\) estimated from 3DFM prediction consistency, confidence support, and RGB correspondences, including correlations within each reference window. The joint local objective is

\begin{equation}
\min_{\{T_i,\rho_i^S\}}\;E_{\mathrm{vis}}+\sum_{\mathcal G}E_L^{\mathcal G}+E_R.
\end{equation}

The 3DFM-derived motion factors connect reference frames and influence other keyframes through the visual graph. They enter the same pose--depth solve without a subsequent pose overwrite.

\textbf{Camera calibration.} Initial intrinsics combine first-window 3DFM estimates with the image-based calibrator AnyCalib~\cite{anycalib}. The same fit used for rotation refinement proposes focal-length updates, accepted only after held-out improvement over a fixed-intrinsics control. We apply half the estimated log-focal change, keep the principal point fixed, and compensate the scale bridge by \(c\leftarrow c/h\), where \(h\) is the applied focal multiplier. Subsequent DBA uses the updated intrinsics.

\input{tables/primary_trajectory_table}

\subsection{Dense Reconstruction}\label{point-cloud-reconstruction}\label{sec:readout}

\textbf{Camera states and depth consolidation.} Once a keyframe pose is no longer subject to DBA updates and the required neighboring views are available, its point cloud can be reconstructed using cached 3DFM depths. For each frame, we store intrinsics \(K_i\) at its last participation in DBA, preserving the calibration associated with its finalized state.

Readout uses the same fixed depth ratio \(\beta\) as motion estimation. For reference frame \(i\), let \(\mathcal K_i\) index its cached 3DFM windows. We consolidate their inverse depths in SLAM units and blend them with optimized SLAM inverse depth \(\rho_i^S\):

\begin{equation}
\begin{gathered}
\rho_i^M(p)=\operatorname*{med}_{k\in\mathcal K_i}
\frac{\beta}{s_k\widehat D_{k,i}(p)},\\
D_i^0(p)=\left[w_i(p)\rho_i^S(p)+
(1-w_i(p))\rho_i^M(p)\right]^{-1}.
\end{gathered}
\end{equation}

The median is computed on the 3DFM prediction grid with invalid depths mapped to zero inverse depth, then bilinearly resampled for fusion. Here \(D_i^0\) is fused depth in SLAM units. The weight \(w_i\in[0,0.1]\) combines native SLAM reliability with the cross-window inverse-depth variance relative to 3DFM--SLAM disagreement. Nonreference keyframes obtain 3DFM depth support by reprojecting nearby reference depths with the finalized camera poses; the appendix details support selection and fusion.

\textbf{Validation and depth refinement.} We discard pixels with low 3DFM confidence or a depth jump coinciding with a normal discontinuity. Cross-view tests reject a pixel only when at least three neighboring views contradict its depth and none supports it. We then evaluate nine fixed depth candidates, obtained by multiplying \(D_i^0\) by nearby scale factors along its camera ray. A candidate is accepted only if past and future views agree and improve patch normalized cross-correlation. The search leaves all camera poses fixed and does not invoke DBA. Denoting the retained depth by \(D_i^F\), points are reconstructed as

\begin{equation}
X_i(p)=R_i^\top\!\left[D_i^F(p)K_i^{-1}\bar p-t_i\right].
\end{equation}

The readout reuses cached 3DFM predictions without modifying the tracking states.

%% file: sections/context_scale_figure.tex
\begin{figure}[t]
\centering
\includegraphics[trim={7.333333bp 565.333333bp 278.000000bp 18.000000bp},clip,width=\columnwidth]{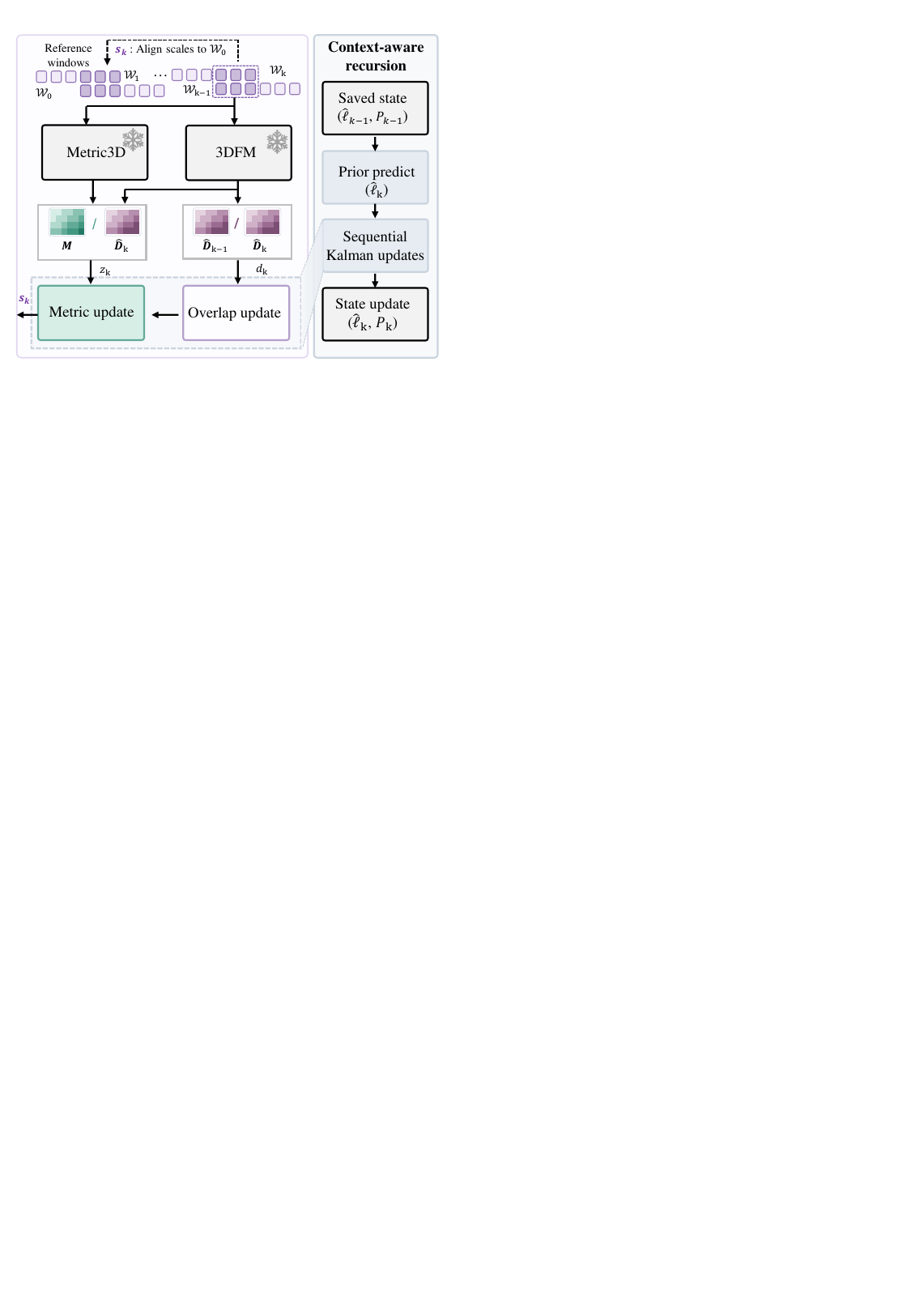}
\caption{\textbf{Contextual Scale Fusion.} Shared-image 3DFM depth ratios yield the relative log-scale observation $d_k$. Metric3D depths $M=\{M_i:i\in\mathcal S_k\}$ yield $z_k$ through the scale bridge $c$. The saved log-scale estimate $\widehat\ell_{k-1}$ and variance $P_{k-1}$ initialize a context-aware prediction, followed by overlap and metric Kalman updates. The posterior estimate $\widehat\ell_k$, with variance $P_k$, determines $s_k$ to align window $\mathcal W_k$ with $\mathcal W_0$.}
\label{fig:context-scale}
\end{figure}

%% file: tables/primary_trajectory_table.tex
\begin{table*}[t]
\centering\fontsize{8}{9.6}\selectfont
\captionsetup{width=\textwidth}
\caption{\textbf{Quantitative comparison of trajectory estimation across six benchmarks.} We report ATE RMSE (m, $\downarrow$) after global $\Sim$ alignment. \textcolor{partialgray}{Gray} indicates incomplete coverage due to failures of the method's native pose estimator; superscripts give completed/total scene counts. \textbf{Bold} and \underline{underlining} mark the best and second-best results. Headers show route-length ranges, and Calibrated denotes supplied GT intrinsics.}
\label{tab:primary}
\setlength{\tabcolsep}{2.5pt}
\renewcommand{\arraystretch}{1.12}
\begin{tabular*}{0.95\textwidth}{@{}c@{\hspace{4pt}}l@{\hspace{3pt}}c@{\hspace{3pt}\extracolsep{\fill}}|rrrrrr@{}}\toprule
 & \multirow{2}{*}{Method} & \multirow{2}{*}{Calibrated} & \multicolumn{1}{c}{KITTI} & \multicolumn{1}{c}{Oxford} & \multicolumn{1}{c}{VBR} & \multicolumn{1}{c}{Kimera} & \multicolumn{1}{c}{vKITTI} & \multicolumn{1}{c@{}}{Waymo}\\
 & & & \multicolumn{1}{c}{\scriptsize 0.4--5.1\,km} & \multicolumn{1}{c}{\scriptsize 0.3--0.8\,km} & \multicolumn{1}{c}{\scriptsize 1.0--5.2\,km} & \multicolumn{1}{c}{\scriptsize 0.6--1.3\,km} & \multicolumn{1}{c}{\scriptsize 0.1--0.7\,km} & \multicolumn{1}{c@{}}{\scriptsize 0.0--0.2\,km}\\\midrule
\input{tables/primary_trajectory_rows}
\end{tabular*}
\end{table*}

%% file: tables/primary_trajectory_rows.tex
\multirow{8}{*}{\rotatebox{90}{Streaming}} & CUT3R & $\times$ & 96.066 & 26.133 & 70.404 & 68.944 & 7.969 & 1.748 \\
 & TTT3R & $\times$ & 68.756 & 18.013 & 65.502 & 63.029 & 3.917 & 1.204 \\
 & LongStream & $\times$ & 65.002 & 29.324 & 49.558 & 30.878 & 2.348 & 0.494 \\
 & LoGeR & $\times$ & 25.441 & 6.658 & 39.231 & 35.633 & 2.044 & 0.740 \\
 & LoGeR$^{*}$ & $\times$ & 18.657 & 6.357 & 31.781 & 12.526 & 1.787 & 0.349 \\
 & LingBot-Map & $\times$ & 34.402 & 7.028 & 25.745 & 56.486 & 2.787 & 0.854 \\
 & HorizonStream & $\times$ & 22.377 & 18.036 & 29.653 & 79.327 & 1.654 & 0.347 \\
 & ABot-Recon & $\times$ & 18.337 & 9.199 & 29.865 & 12.163 & 0.576 & 0.303 \\
\midrule
\multirow{10}{*}{\rotatebox{90}{Optimized}} & DROID-SLAM & $\checkmark$ & 64.026 & 12.842 & 89.203 & 72.261 & 2.347 & 1.096 \\
 & DROID-W & $\checkmark$ & 32.864 & 6.533 & 25.670 & \underline{12.033} & 2.751 & 0.728 \\
 & DPVO++ & $\checkmark$ & 31.122 & 10.909 & 93.583 & 41.870 & \underline{0.533} & \textbf{0.249} \\
 & MASt3R-SLAM & $\times$ & \textcolor{partialgray}{178.850\textsuperscript{9/11}} & \textcolor{partialgray}{34.702\textsuperscript{12/13}} & \textcolor{partialgray}{93.817\textsuperscript{6/7}} & 99.424 & 57.367 & 7.943 \\
 & VGGT-SLAMv2 & $\times$ & 56.055 & 26.400 & 22.932 & 64.091 & 7.520 & 1.797 \\
 & Pi3MOS-SLAM & $\times$ & 84.054 & 21.008 & 69.189 & 26.218 & 16.349 & 6.541 \\
 & SURE-Map & $\times$ & 17.231 & 8.833 & 28.805 & 56.418 & 1.492 & 0.821 \\
 & Anchor3 & $\times$ & 62.070 & 15.226 & 35.152 & 31.064 & 2.502 & 0.439 \\
 & MetricTrail & $\times$ & \underline{14.086} & \underline{4.245} & \underline{19.801} & 17.245 & 0.859 & 0.532 \\
\midrule
 & \textbf{ConsCa (ours)} & $\times$ & \textbf{12.735} & \textbf{4.193} & \textbf{13.685} & \textbf{10.212} & \textbf{0.512} & \underline{0.296} \\
\bottomrule

%% file: sections/experiments.tex
\section{Experiments}
\label{sec:exp}

\subsection{Datasets and Evaluation}
We evaluate camera trajectories on KITTI~\cite{kitti}, Oxford Spires~\cite{oxford}, VBR~\cite{vbr}, Kimera-Multi~\cite{kimeramulti}, Virtual KITTI2~\cite{vkitti}, and Waymo testing16~\cite{waymo}, and examine temporal scale consistency on representative long routes. These benchmarks span real and synthetic driving and outdoor robotic mapping; Kimera-Multi includes six independent Campus-Outdoor robot trajectories. Dense reconstruction is evaluated on ETH3D~\cite{eth3d}, Oxford Spires, 7Scenes~\cite{seven}, and TUM RGB-D~\cite{tum}, covering indoor scenes and outdoor environments. RGB frames are processed in temporal order. Ground-truth camera poses and 3D geometry are used only for evaluation.

We report the root mean square error (RMSE) of absolute trajectory error (ATE)~\cite{tum} after one global $\Sim$ alignment~\cite{umeyama1991} per sequence, averaging successful sequences with equal weight. Temporal scale ratios compare local estimates with a fixed calibration fitted to the first 20\% of common scoring frames; local windows cover 10\% of sequence progress with a 2\% stride. Dense reconstruction is measured by Chamfer distance (CD, meters)~\cite{occupancy} and F1 (percent)~\cite{tanksandtemples}, with distance thresholds in meters indicated by subscripts in Table~\ref{tab:geometry}. Method-specific input-frame sampling and trajectory evaluation timestamps are detailed in the supplement.

\paragraph{Compared methods.}
We compare streaming reconstruction methods CUT3R~\cite{cut3r}, TTT3R~\cite{ttt3r}, LongStream~\cite{longstream}, LoGeR~\cite{loger}, LingBot-Map~\cite{lingbot}, HorizonStream~\cite{horizonstream}, and ABot-Recon~\cite{abotrecon} with optimization-based methods DROID-SLAM~\cite{droid}, DROID-W~\cite{droidw}, DPVO/DPVO++~\cite{dpvo,dpvslam}, MASt3R-SLAM~\cite{mast3rslam}, VGGT-SLAMv2~\cite{vggtslam2}, Pi3MOS-SLAM~\cite{pi3mosslam}, SURE-Map~\cite{suremap}, Anchor3~\cite{anchor3r}, and MetricTrail~\cite{metrictrail}. LoGeR$^{*}$ denotes the pose-aligned LoGeR variant. All baselines are configured and evaluated according to the instructions in their official code repositories.

\input{tables/vbr_per_sequence_table}
\input{sections/trajectory_comparison_figure}
\input{sections/local_scale_figure}

\subsection{Implementation Details}
\label{sec:implementation}
We use DROID-W~\cite{droidw} as the SLAM backbone, the Pi3X release of $\pi^3$~\cite{pi3}, and pretrained Metric3D v2~\cite{metric3d} and RoMa~\cite{roma} without additional training. Initial camera intrinsics combine pretrained AnyCalib~\cite{anycalib} estimates with first-window 3DFM predictions. For long sequences, reference frames are sampled every 2 to 4 SLAM keyframes and grouped into windows of 10. Dense reconstruction uses 64-frame reference windows, with 50\% overlap in both settings. RoMa matching uses images resized to 640 pixels in width, and rotation refinement uses two-fold spatial validation with a one-pixel noise scale.

\subsection{Long-Sequence Trajectory Estimation}
\label{sec:trajectory-evaluation}
Our method achieves the lowest average ATE RMSE on five of six benchmarks and the second-lowest on the remaining benchmark (Table~\ref{tab:primary}). It ranks first on all three benchmarks with kilometer-scale trajectories: KITTI, VBR, and Kimera-Multi. Table~\ref{tab:vbr-scenes} further examines long VBR sequences spanning up to 18,846 frames and 5.20\,km, where our method reduces average RMSE by 30.9\% relative to the next-best method, MetricTrail.

The representative comparisons in Fig.~\ref{fig:qualitative} show that our method more closely follows the reference paths while preserving route shape and spatial extent over extended traversals.

\subsection{Scale Drift and Trajectory Error}
\label{sec:scale}
Figure~\ref{fig:scale} examines temporal scale consistency along representative long routes. Our method maintains local scale ratios close to the initial calibration as the sequence progresses, reducing sustained expansion and contraction. This stability complements the trajectory results by showing that geometric scale is preserved over extended motion.

\FloatBarrier
\subsection{Dense Reconstruction}
\label{sec:dense-reconstruction}
\input{sections/dense_comparison_figure}
\input{tables/geometry_table}
Table~\ref{tab:geometry} shows consistent improvements over the SLAM backbone in both CD and F1. Our method achieves the highest F1 across all four benchmarks and ranks first or second in CD, indicating gains in both surface coverage and geometric fidelity. On the large-scale Oxford benchmark, it attains an F1 of 91.3\% with a CD of 1.635\,m. The qualitative comparison in Fig.~\ref{fig:dense-qualitative} corroborates these improvements at the map level.

\subsection{Component Ablation}
\label{sec:ablation}
\begin{table}[t]
\centering\fontsize{8}{9.4}\selectfont
\caption{\textbf{Ablation of scale and rotation constraints.} We report ATE RMSE (m, $\downarrow$), averaged over scenes. The base model is our SLAM backbone (Sec.~\ref{sec:implementation}). Main rows add components cumulatively; indented variants use a single observation update. \textbf{Bold} marks the lowest error.}
\label{tab:causal}
\setlength{\tabcolsep}{2pt}
\renewcommand{\arraystretch}{1.14}
\begin{tabular*}{\columnwidth}{@{\extracolsep{\fill}}lcccc@{}}\toprule
Configuration & KITTI & Oxford & VBR & vKITTI\\\midrule
\input{tables/cumulative_ablation_rows}
\end{tabular*}
\end{table}
Table~\ref{tab:causal} starts from the base SLAM model and adds motion anchors, Contextual Scale Fusion (CSF), and refined rotation factors in BA. All configurations use our selected inputs and estimated intrinsics; the DROID-W comparator in Table~\ref{tab:primary} uses supplied intrinsics. The motion-anchor configuration fixes $s_k=1$, converting Pi3X camera separations to SLAM units using only $1/\beta$; CSF additionally estimates the window scale $s_k$. The two indented variants retain the same context-aware prediction but perform a single Kalman update per valid window transition, using either the overlap observation $d_k$ or the metric-depth observation $z_k$, whereas CSF applies both sequentially (Sec.~\ref{sec:window}).

Metric-only updates improve on fixed-conversion motion anchors across all four benchmarks, while overlap-only updates improve two. 
Fusion outperforms both single-update variants on all four benchmarks, supporting the complementary roles of the two observations. 
The full model improves most benchmark averages over CSF, with a modest increase in KITTI RMSE.

%% file: tables/vbr_per_sequence_table.tex
\begin{table}[t]
\centering\fontsize{6.6}{8.0}\selectfont
\caption{\textbf{Quantitative comparison of trajectory estimation on VBR.} Per-sequence ATE RMSE (m, $\downarrow$). Headers give full-video frame counts and route lengths. \textbf{Bold} and \underline{underlining} mark the best and second-best results.}
\label{tab:vbr-scenes}
\setlength{\tabcolsep}{0.75pt}
\renewcommand{\arraystretch}{1.12}
\begin{tabular*}{\columnwidth}{@{\extracolsep{\fill}}clrrrrrrrr@{}}\toprule
& \shortstack[l]{Method\\~\\~} & \multicolumn{1}{c}{\fontsize{5.2}{6.4}\selectfont\shortstack{campus\_0\\12042 fr.\\2.73 km}} & \multicolumn{1}{c}{\fontsize{5.2}{6.4}\selectfont\shortstack{campus\_1\\11671 fr.\\2.95 km}} & \multicolumn{1}{c}{\fontsize{5.2}{6.4}\selectfont\shortstack{ciampino\_1\\18846 fr.\\5.20 km}} & \multicolumn{1}{c}{\fontsize{5.2}{6.4}\selectfont\shortstack{colosseo\_0\\8815 fr.\\1.45 km}} & \multicolumn{1}{c}{\fontsize{5.2}{6.4}\selectfont\shortstack{diag\_0\\10021 fr.\\1.02 km}} & \multicolumn{1}{c}{\fontsize{5.2}{6.4}\selectfont\shortstack{pincio\_0\\11142 fr.\\1.27 km}} & \multicolumn{1}{c}{\fontsize{5.2}{6.4}\selectfont\shortstack{spagna\_0\\14141 fr.\\1.56 km}} & \shortstack{Avg.\\~\\~}\\\midrule
\input{tables/vbr_per_sequence_rows}
\end{tabular*}
\end{table}

%% file: tables/vbr_per_sequence_rows.tex
\multirow{8}{*}{\rotatebox{90}{Streaming}} & CUT3R & 58.36 & 61.87 & 173.80 & 75.42 & 25.86 & 48.91 & 48.62 & 70.40 \\
 & TTT3R & 56.42 & 52.21 & 173.36 & 73.48 & 31.11 & 37.03 & 34.91 & 65.50 \\
 & LongStream & 39.04 & 41.38 & 79.50 & 73.99 & 36.72 & 29.64 & 46.64 & 49.56 \\
 & LoGeR & 25.96 & 36.39 & 102.66 & 25.96 & 30.90 & 27.77 & 24.97 & 39.23 \\
 & LoGeR$^{*}$ & 22.46 & 34.96 & 44.53 & 49.40 & 32.88 & 11.17 & 27.07 & 31.78 \\
 & LingBot-Map & 18.23 & 16.51 & 61.74 & \underline{11.92} & 23.67 & 22.97 & 25.18 & 25.74 \\
 & HorizonStream & 29.51 & 24.90 & \underline{30.05} & 41.44 & 25.58 & 27.57 & 28.53 & 29.65 \\
 & ABot-Recon & 10.86 & 17.28 & 54.58 & 47.99 & 27.99 & 21.12 & 29.24 & 29.87 \\
\midrule
\multirow{9}{*}{\rotatebox{90}{Optimized}} & DROID-SLAM & 131.84 & 84.07 & 174.34 & 78.00 & 36.54 & 59.91 & 59.71 & 89.20 \\
 & DROID-W & 30.95 & 25.22 & 58.35 & 13.63 & 23.78 & 13.00 & 14.76 & 25.67 \\
 & DPVO & 108.21 & 59.55 & 109.36 & 75.55 & 35.51 & 56.64 & 56.01 & 71.55 \\
 & VGGT-SLAMv2 & 25.62 & 21.00 & 45.12 & 19.55 & \textbf{6.77} & 31.84 & \underline{10.64} & 22.93 \\
 & Pi3MOS-SLAM & 84.60 & 85.61 & 129.16 & 74.70 & 35.66 & 32.53 & 42.06 & 69.19 \\
 & SURE-Map & 16.42 & \underline{14.54} & 59.15 & 19.69 & 24.41 & 32.19 & 35.23 & 28.81 \\
 & Anchor3 & 18.71 & 22.45 & 83.43 & 21.05 & 33.38 & 31.99 & 35.06 & 35.15 \\
 & MetricTrail & \underline{9.42} & 15.87 & 30.86 & 27.88 & 32.12 & \underline{10.69} & 11.77 & \underline{19.80} \\
\midrule
 & \textbf{ConsCa (ours)} & \textbf{9.31} & \textbf{13.60} & \textbf{28.28} & \textbf{10.71} & \underline{18.33} & \textbf{8.60} & \textbf{6.96} & \textbf{13.68} \\
\bottomrule

%% file: sections/trajectory_comparison_figure.tex
\begin{figure*}[t]
\centering\includegraphics[width=\textwidth]{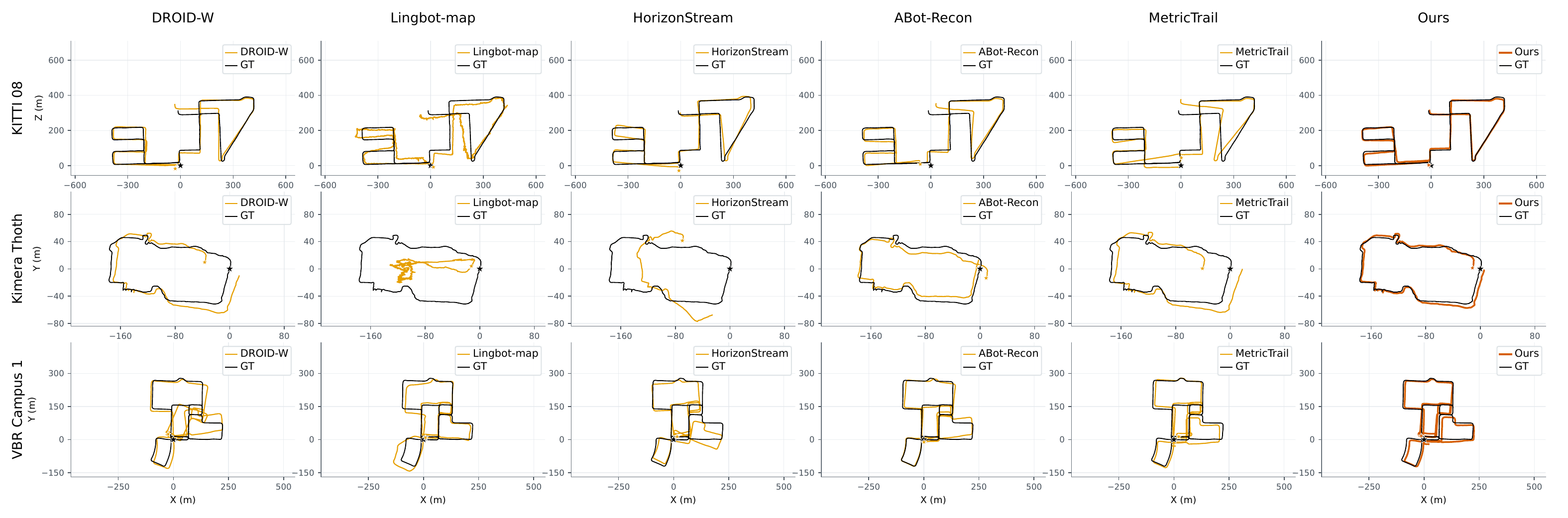}
\caption{\textbf{Qualitative comparison of camera trajectories.} Across representative long sequences, our method more closely follows the ground-truth trajectories than competing methods, preserving route shape and spatial extent while exhibiting less accumulated drift.}
\label{fig:qualitative}
\end{figure*}

%% file: sections/local_scale_figure.tex
\begin{figure}[t]
\centering\includegraphics[width=\columnwidth]{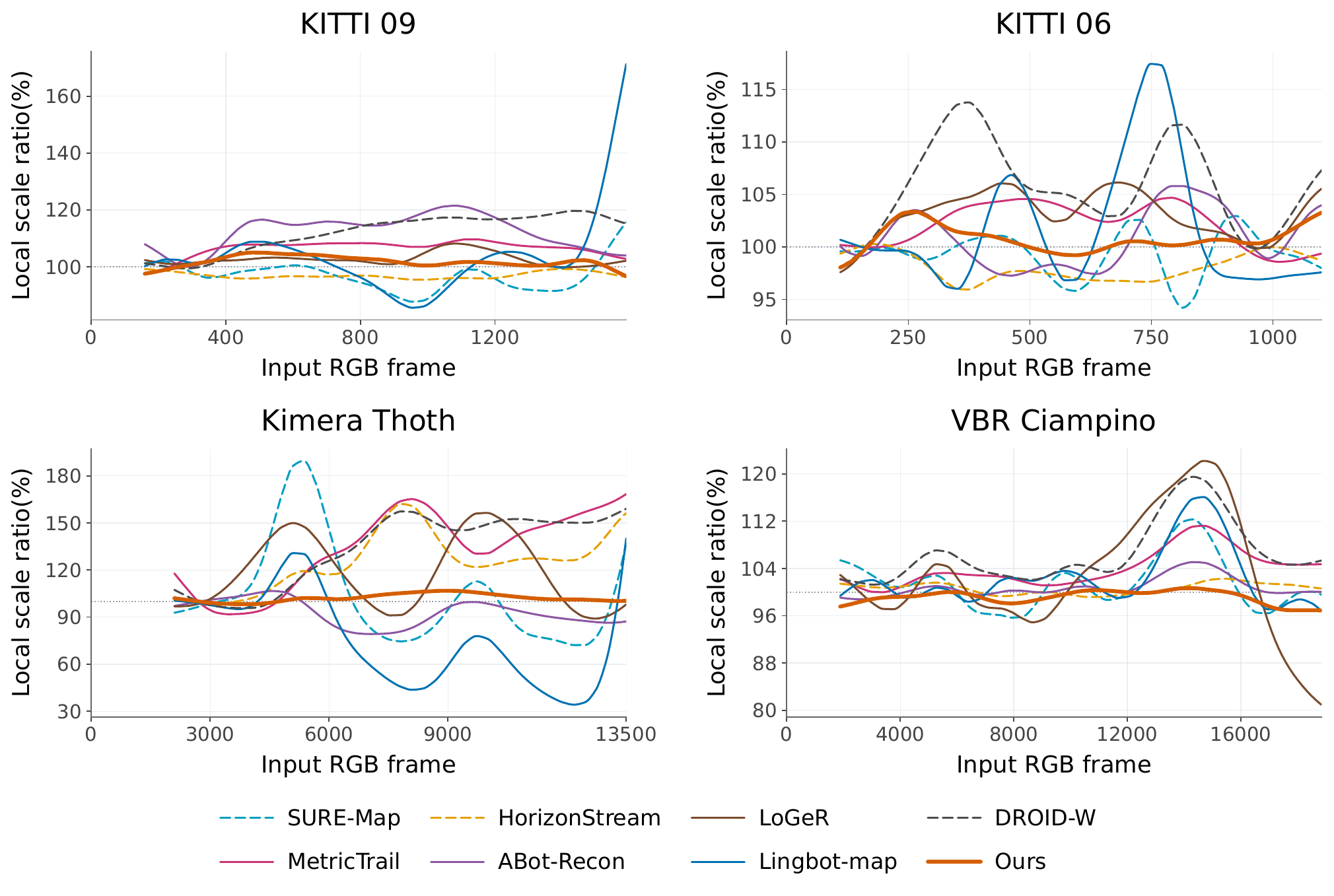}
\caption{\textbf{Local scale evolution.} Local scale ratios are evaluated relative to the initial calibration in Sec.~4.1. Values close to 100\% indicate scale consistency.}
\label{fig:scale}
\end{figure}

%% file: sections/dense_comparison_figure.tex
\begin{figure*}[t]
\centering\includegraphics[width=\textwidth]{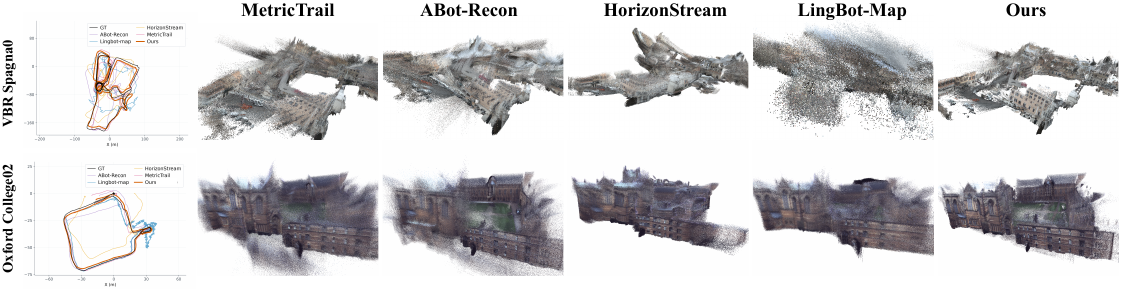}
\caption{\textbf{Qualitative comparison of dense reconstruction.} Our method preserves more continuous building structures and clearer facade boundaries, with fewer visible distortions and missing regions.}
\label{fig:dense-qualitative}
\end{figure*}

%% file: tables/geometry_table.tex
\begin{table}[t]
\centering\scriptsize
\caption{\textbf{Quantitative comparison of Dense Reconstruction.} Scores are averaged over sequences. \textcolor{partialgray}{Gray} entries exclude failed sequences. \textbf{Bold} and \underline{underlining} denote the best and second-best results, respectively.}
\label{tab:geometry}
\setlength{\tabcolsep}{0.6pt}
\renewcommand{\arraystretch}{1.12}
\begin{tabular*}{\columnwidth}{@{\extracolsep{\fill}}clcc@{\hspace{2.5pt}}cc@{\hspace{2.5pt}}cc@{\hspace{2.5pt}}cc@{}}\toprule
&&\multicolumn{2}{c}{ETH3D}&\multicolumn{2}{c}{Oxford}&\multicolumn{2}{c}{7Scenes}&\multicolumn{2}{c}{TUM}\\
\cmidrule(lr){3-4}\cmidrule(lr){5-6}\cmidrule(lr){7-8}\cmidrule(lr){9-10}
& Method & CD$\downarrow$ & $\mathrm{F1}_{0.25}\!\uparrow$ & CD$\downarrow$ & $\mathrm{F1}_{4}\!\uparrow$ & CD$\downarrow$ & $\mathrm{F1}_{0.05}\!\uparrow$ & CD$\downarrow$ & $\mathrm{F1}_{0.25}\!\uparrow$\\\midrule
\input{tables/geometry_rows}
\end{tabular*}
\end{table}

%% file: tables/geometry_rows.tex
\multirow{7}{*}{\rotatebox{90}{Streaming}} & CUT3R & 0.561 & 63.5 & 7.058 & 47.7 & 0.064 & 64.8 & 0.416 & 66.3 \\
 & TTT3R & 0.378 & 64.0 & 6.833 & 52.3 & 0.052 & 72.5 & 0.379 & 69.4 \\
 & LongStream & 1.261 & 23.8 & 3.208 & 72.1 & 0.142 & 39.7 & 0.556 & 53.0 \\
 & LoGeR & \underline{0.124} & \underline{85.5} & 2.040 & 86.3 & \underline{0.032} & \underline{85.6} & 0.410 & 75.0 \\
 & LingBot-Map & 0.269 & 75.5 & 8.690 & 43.0 & 0.038 & 81.8 & 0.319 & 73.7 \\
 & HorizonStream & 0.276 & 69.3 & 4.970 & 89.0 & 0.193 & 67.9 & 0.341 & 73.0 \\
 & ABot-Recon & 0.847 & 32.2 & \textbf{1.614} & \underline{90.0} & 0.041 & 79.5 & 0.381 & \underline{75.6} \\
\midrule
\multirow{9}{*}{\rotatebox{90}{Optimized}} & DROID-SLAM & 1.846 & 14.7 & 4.496 & 64.7 & 0.258 & 36.1 & 1.320 & 30.6 \\
 & DROID-W & 1.418 & 27.0 & 11.531 & 88.5 & 0.110 & 58.3 & 0.574 & 58.8 \\
 & MASt3R-SLAM & 0.732 & 74.5 & \textcolor{partialgray}{10.368} & \textcolor{partialgray}{39.2} & 0.057 & 76.6 & 0.516 & 63.2 \\
 & VGGT-SLAMv2 & 0.455 & 75.6 & 7.796 & 58.6 & 0.087 & 68.8 & 0.530 & 55.9 \\
 & Pi3MOS-SLAM & 1.513 & 26.1 & 3.075 & 75.1 & 0.045 & 77.4 & 0.466 & 69.6 \\
 & SURE-Map & 0.278 & 75.1 & 1.808 & 88.6 & 0.038 & 82.7 & \underline{0.317} & 73.8 \\
 & Anchor3 & 0.417 & 61.5 & 2.160 & 84.0 & 0.240 & 71.7 & 0.347 & 74.9 \\
 & MetricTrail & 1.250 & 21.1 & 1.874 & 87.1 & 0.040 & 75.7 & 0.421 & 68.4 \\
\midrule
 & \textbf{ConsCa (ours)} & \textbf{0.091} & \textbf{90.6} & \underline{1.635} & \textbf{91.3} & \textbf{0.028} & \textbf{86.6} & \textbf{0.312} & \textbf{80.7} \\
\bottomrule

%% file: tables/cumulative_ablation_rows.tex
Base model & 75.855 & 21.205 & 66.127 & 4.879 \\
+ Motion anchors ($\beta$ only) & 15.299 & 8.312 & 24.261 & 2.931 \\
\addlinespace[2pt]
+ Contextual Scale Fusion & \textbf{11.959} & 5.754 & 14.521 & 0.752 \\
\hspace{0.9em}\textit{Single overlap update} & 16.841 & 8.588 & 17.795 & 0.985 \\
\hspace{0.9em}\textit{Single metric update} & 12.570 & 6.645 & 15.727 & 1.950 \\
\midrule
+ Refined rotations (full) & 12.735 & \textbf{4.193} & \textbf{13.685} & \textbf{0.512} \\
\bottomrule

%% file: sections/conclusion.tex
\section{Conclusion}
We presented \method{}, a framework that couples context-aware scale estimation with scale-anchored local motion optimization. 
ConsCa incorporates aligned geometric priors into local BA without additional training. 
Experiments demonstrate accurate trajectory estimation on long monocular sequences with over 10,000 frames and trajectories exceeding 5 km, as well as high-quality dense point-cloud reconstruction.

%% file: references.bib
@article{efron,
  author={Efron, Bradley and Stein, Charles},
  title={The Jackknife Estimate of Variance},
  journal={The Annals of Statistics},
  volume={9},
  number={3},
  pages={586--596},
  year={1981},
  doi={10.1214/aos/1176345462},
  url={https://projecteuclid.org/journals/annals-of-statistics/volume-9/issue-3/The-Jackknife-Estimate-of-Variance/10.1214/aos/1176345462.full},
}

@book{bucy,
  author={Bucy, Richard S. and Joseph, Peter D.},
  title={Filtering for Stochastic Processes with Applications to Guidance},
  publisher={Interscience Publishers},
  address={New York},
  year={1968},
  isbn={9780470116524},
  url={https://books.google.com/books?id=Ot1QAAAAMAAJ},
}

@inproceedings{kimeramulti,
  title={Resilient and Distributed Multi-Robot Visual {SLAM}: Datasets, Experiments, and Lessons Learned},
  author={Tian, Yulun and Chang, Yun and Quang, Long and Schang, Arthur and Nieto-Granda, Carlos and How, Jonathan P. and Carlone, Luca},
  booktitle={IEEE/RSJ International Conference on Intelligent Robots and Systems (IROS)},
  year={2023},
  doi={10.1109/IROS55552.2023.10342377},
  url={https://arxiv.org/abs/2304.04362},
}

@article{umeyama1991,
  title={Least-Squares Estimation of Transformation Parameters Between Two Point Patterns},
  author={Umeyama, Shinji},
  journal={IEEE Transactions on Pattern Analysis and Machine Intelligence},
  volume={13},
  number={4},
  pages={376--380},
  year={1991},
  doi={10.1109/34.88573},
}

@article{kalman1960,
  title={A New Approach to Linear Filtering and Prediction Problems},
  author={Kalman, R. E.},
  journal={Journal of Basic Engineering},
  volume={82},
  number={1},
  pages={35--45},
  year={1960},
  doi={10.1115/1.3662552},
}

@inproceedings{droid,
  title={{DROID-SLAM: Deep Visual SLAM for Monocular, Stereo, and RGB-D Cameras}},
  author={Teed, Zachary and Deng, Jia},
  year={2021},
  booktitle={Advances in Neural Information Processing Systems},
  volume={34},
  url={https://arxiv.org/abs/2108.10869},
}

@inproceedings{droidw,
  title={{DROID-SLAM in the Wild}},
  author={Li, Moyang and Zhu, Zihan and Pollefeys, Marc and Barath, Daniel},
  year={2026},
  booktitle={Proceedings of the IEEE/CVF Conference on Computer Vision and Pattern Recognition},
  url={https://arxiv.org/abs/2603.19076},
}

@inproceedings{dpvo,
  title={{Deep Patch Visual Odometry}},
  author={Teed, Zachary and Lipson, Lahav and Deng, Jia},
  year={2023},
  url={https://proceedings.neurips.cc/paper_files/paper/2023/hash/7ac484b0f1a1719ad5be9aa8c8455fbb-Abstract-Conference.html},
  booktitle={Advances in Neural Information Processing Systems},
  volume={36},
}

@inproceedings{dust3r,
  title={{DUSt3R: Geometric 3D Vision Made Easy}},
  author={Wang, Shuzhe and Leroy, Vincent and Cabon, Yohann and Chidlovskii, Boris and Revaud, Jerome},
  year={2024},
  booktitle={Proceedings of the IEEE/CVF Conference on Computer Vision and Pattern Recognition},
  url={https://arxiv.org/abs/2312.14132},
}

@inproceedings{mast3r,
  title={{Grounding Image Matching in 3D with MASt3R}},
  author={Leroy, Vincent and Cabon, Yohann and Revaud, Jérôme},
  year={2024},
  booktitle={European Conference on Computer Vision},
  url={https://www.ecva.net/papers/eccv_2024/papers_ECCV/html/9080_ECCV_2024_paper.php},
}

@inproceedings{vggt,
  title={{VGGT: Visual Geometry Grounded Transformer}},
  author={Wang, Jianyuan and Chen, Minghao and Karaev, Nikita and Vedaldi, Andrea and Rupprecht, Christian and Novotny, David},
  year={2025},
  booktitle={Proceedings of the IEEE/CVF Conference on Computer Vision and Pattern Recognition},
  url={https://arxiv.org/abs/2503.11651},
}

@inproceedings{pi3,
  title={{$\pi^3$: Permutation-Equivariant Visual Geometry Learning}},
  author={Wang, Yifan and Zhou, Jianjun and Zhu, Haoyi and Chang, Wenzheng and Zhou, Yang and Li, Zizun and Chen, Junyi and Pang, Jiangmiao and Shen, Chunhua and He, Tong},
  year={2026},
  booktitle={International Conference on Learning Representations},
  url={https://proceedings.iclr.cc/paper_files/paper/2026/hash/11a09e0aaa74867c6b0719c639fc09f8-Abstract-Conference.html},
}

@article{metric3d,
  title={{Metric3Dv2: A Versatile Monocular Geometric Foundation Model for Zero-shot Metric Depth and Surface Normal Estimation}},
  author={Hu, Mu and Yin, Wei and Zhang, Chi and Cai, Zhipeng and Long, Xiaoxiao and Wang, Kaixuan and Chen, Hao and Yu, Gang and Shen, Chunhua and Shen, Shaojie},
  year={2024},
  journal={IEEE Transactions on Pattern Analysis and Machine Intelligence},
  url={https://arxiv.org/abs/2404.15506},
  volume={46},
  number={12},
  pages={10579--10596},
  doi={10.1109/TPAMI.2024.3444912},
}

@inproceedings{mast3rslam,
  title={{MASt3R-SLAM: Real-Time Dense SLAM with 3D Reconstruction Priors}},
  author={Murai, Riku and Dexheimer, Eric and Davison, Andrew J.},
  year={2025},
  booktitle={Proceedings of the IEEE/CVF Conference on Computer Vision and Pattern Recognition},
  url={https://arxiv.org/abs/2412.12392},
}

@inproceedings{vggtslam,
  title={{VGGT-SLAM: Dense RGB SLAM Optimized on the SL(4) Manifold}},
  author={Maggio, Dominic and Lim, Hyungtae and Carlone, Luca},
  year={2025},
  booktitle={Advances in Neural Information Processing Systems},
  volume={38},
  doi={10.52202/085713-4324},
  url={https://arxiv.org/abs/2505.12549},
}

@inproceedings{roma,
  title={{RoMa: Robust Dense Feature Matching}},
  author={Edstedt, Johan and Sun, Qiyu and B\"okman, Georg and Wadenb\"ack, M\r{a}rten and Felsberg, Michael},
  booktitle={Proceedings of the IEEE/CVF Conference on Computer Vision and Pattern Recognition},
  year={2024},
  pages={19790--19800},
  url={https://openaccess.thecvf.com/content/CVPR2024/html/Edstedt_RoMa_Robust_Dense_Feature_Matching_CVPR_2024_paper.html},
}

@inproceedings{cut3r,
  title={{Continuous 3D Perception Model with Persistent State}},
  author={Wang, Qianqian and Zhang, Yifei and Holynski, Aleksander and Efros, Alexei A. and Kanazawa, Angjoo},
  year={2025},
  url={https://openaccess.thecvf.com/content/CVPR2025/html/Wang_Continuous_3D_Perception_Model_with_Persistent_State_CVPR_2025_paper.html},
  booktitle={Proceedings of the IEEE/CVF Conference on Computer Vision and Pattern Recognition},
}

@inproceedings{ttt3r,
  title={{TTT3R: 3D Reconstruction as Test-Time Training}},
  author={Chen, Xingyu and Chen, Yue and Xiu, Yuliang and Geiger, Andreas and Chen, Anpei},
  year={2026},
  url={https://arxiv.org/abs/2509.26645},
  booktitle={International Conference on Learning Representations},
}

@article{loger,
  title={{LoGeR: Long-Context Geometric Reconstruction with Hybrid Memory}},
  author={Zhang, Junyi and Herrmann, Charles and Hur, Junhwa and Sun, Chen and Yang, Ming-Hsuan and Cole, Forrester and Darrell, Trevor and Sun, Deqing},
  year={2026},
  journal={arXiv preprint arXiv:2603.03269},
  url={https://arxiv.org/abs/2603.03269},
}

@article{lingbot,
  title={{LingBot-Map: Geometric Context Transformer for Streaming 3D Reconstruction}},
  author={Chen, Lin-Zhuo and Gao, Jian and Zhang, Shangzhan and Chen, Yihang and Cheng, Ka Leong and Sun, Yipengjing and Hu, Liangxiao and Xue, Nan and Zhu, Xing and Shen, Yujun and Yao, Yao and Xu, Yinghao},
  year={2026},
  journal={arXiv preprint arXiv:2604.14141},
  url={https://arxiv.org/abs/2604.14141},
}

@inproceedings{horizonstream,
  title={{HorizonStream: Long-Horizon Attention for Streaming 3D Reconstruction}},
  author={Cheng, Chong and Tao, Peilin and Yao, Nanjie and Ding, Guanzhi and Chen, Xianda and Du, Yuansen and Guo, Xiaoyang and Yin, Wei and Ren, Weiqiang and Zhang, Qian and Chen, Zhengqing and Wang, Hao},
  year={2026},
  booktitle={Advances in Neural Information Processing Systems},
  url={https://arxiv.org/abs/2605.23889},
}

@inproceedings{longstream,
  title={{LongStream: Long-Sequence Streaming Autoregressive Visual Geometry}},
  author={Cheng, Chong and Chen, Xianda and Xie, Tao and Yin, Wei and Ren, Weiqiang and Zhang, Qian and Guo, Xiaoyang and Wang, Hao},
  year={2026},
  booktitle={Proceedings of the IEEE/CVF Conference on Computer Vision and Pattern Recognition},
  pages={272--283},
  url={https://openaccess.thecvf.com/content/CVPR2026/html/Cheng_LongStream_Long-Sequence_Streaming_Autoregressive_Visual_Geometry_CVPR_2026_paper.html},
}

@inproceedings{kitti,
  title={{Are We Ready for Autonomous Driving? The KITTI Vision Benchmark Suite}},
  author={Geiger, Andreas and Lenz, Philip and Urtasun, Raquel},
  year={2012},
  booktitle={Proceedings of the IEEE Conference on Computer Vision and Pattern Recognition},
  url={https://www.cvlibs.net/datasets/kitti/},
}

@article{vkitti,
  title={{Virtual KITTI 2}},
  author={Cabon, Yohann and Murray, Naila and Humenberger, Martin},
  year={2020},
  journal={arXiv preprint arXiv:2001.10773},
  url={https://arxiv.org/abs/2001.10773},
}

@article{oxford,
  title={{The Oxford Spires Dataset: Benchmarking Large-Scale LiDAR-Visual Localisation, Reconstruction and Radiance Field Methods}},
  author={Tao, Yifu and Mu{\~n}oz-Ba{\~n}{\'o}n, Miguel {\'A}ngel and Zhang, Lintong and Wang, Jiahao and Fu, Lanke Frank Tarimo and Fallon, Maurice},
  year={2025},
  journal={International Journal of Robotics Research},
  url={https://dynamic.robots.ox.ac.uk/datasets/oxford-spires/},
}

@inproceedings{waymo,
  title={{Scalability in Perception for Autonomous Driving: Waymo Open Dataset}},
  author={Sun, Pei and Kretzschmar, Henrik and Dotiwalla, Xerxes and Chouard, Aurelien and Patnaik, Vijaysai and Tsui, Paul and Guo, James and Zhou, Yin and Chai, Yuning and Caine, Benjamin and Vasudevan, Vijay and Han, Wei and Ngiam, Jiquan and Zhao, Hang and Timofeev, Aleksei and Ettinger, Scott and Krivokon, Maxim and Gao, Amy and Joshi, Aditya and Zhang, Yu and Shlens, Jonathon and Chen, Zhifeng and Anguelov, Dragomir},
  year={2020},
  booktitle={Proceedings of the IEEE/CVF Conference on Computer Vision and Pattern Recognition},
  url={https://openaccess.thecvf.com/content_CVPR_2020/html/Sun_Scalability_in_Perception_for_Autonomous_Driving_Waymo_Open_Dataset_CVPR_2020_paper.html},
}

@inproceedings{eth3d,
  title={{A Multi-View Stereo Benchmark with High-Resolution Images and Multi-Camera Videos}},
  author={Schops, Thomas and Schonberger, Johannes L. and Galliani, Silvano and Sattler, Torsten and Schindler, Konrad and Pollefeys, Marc and Geiger, Andreas},
  year={2017},
  booktitle={Proceedings of the IEEE Conference on Computer Vision and Pattern Recognition},
  url={https://openaccess.thecvf.com/content_cvpr_2017/html/Schops_A_Multi-View_Stereo_CVPR_2017_paper.html},
}

@inproceedings{seven,
  title={{Scene Coordinate Regression Forests for Camera Relocalization in RGB-D Images}},
  author={Shotton, Jamie and Glocker, Ben and Zach, Christopher and Izadi, Shahram and Criminisi, Antonio and Fitzgibbon, Andrew},
  year={2013},
  booktitle={Proceedings of the IEEE Conference on Computer Vision and Pattern Recognition},
  url={https://www.microsoft.com/en-us/research/publication/scene-coordinate-regression-forests-for-camera-relocalization-in-rgb-d-images/},
}

@inproceedings{tum,
  title={{A Benchmark for the Evaluation of RGB-D SLAM Systems}},
  author={Sturm, J{\"u}rgen and Engelhard, Nikolas and Endres, Felix and Burgard, Wolfram and Cremers, Daniel},
  year={2012},
  booktitle={IEEE/RSJ International Conference on Intelligent Robots and Systems},
  doi={10.1109/IROS.2012.6385773},
  url={https://portal.fis.tum.de/en/publications/a-benchmark-for-the-evaluation-of-rgb-d-slam-systems/},
}

@article{anchor3r,
  title={{Anchor3R: Streaming 3D Reconstruction with Transient Anchors for Long-Horizon Visual Mapping}},
  author={Tao, Peilin and Cheng, Chong and Du, Yuansen and Song, Caiwei and Chen, Zhengqing and Guo, Xiaoyang and Yin, Wei and Ren, Weiqiang and Zhang, Qian and Cui, Hainan and Shen, Shuhan},
  year={2026},
  journal={arXiv preprint arXiv:2606.05035},
  note={Version 2},
  url={https://arxiv.org/abs/2606.05035v2},
}

@inproceedings{vbr,
  title={{VBR: A Vision Benchmark in Rome}},
  author={Brizi, Leonardo and Giacomini, Emanuele and Di Giammarino, Luca and Ferrari, Simone and Salem, Omar and De Rebotti, Lorenzo and Grisetti, Giorgio},
  booktitle={ICRA},
  year={2024},
  pages={15868--15874},
  url={https://arxiv.org/abs/2404.11322},
}

@inproceedings{anycalib,
  title={{AnyCalib: On-Manifold Learning for Model-Agnostic Single-View Camera Calibration}},
  author={Tirado-Garín, Javier and Civera, Javier},
  booktitle={ICCV},
  year={2025},
  url={https://arxiv.org/abs/2503.12701},
}

@article{suremap,
  title={{SURE-Map: Self-Correcting Streaming Geometric Foundation Models}},
  author={Liu, Mingkai and Zhao, Hao and Zuo, Xingxing},
  journal={arXiv preprint arXiv:2609.15795},
  year={2026},
  url={https://arxiv.org/abs/2609.15795v2},
}

@article{abotrecon,
  title={{Revisiting Local Context for Long-Horizon Streaming 3D Reconstruction}},
  author={Han, Jiarong and Xiong, Jincheng and Liu, Yuzhou and Shi, Linzhe and Wu, Changjie and Guo, Ning and Xu, Mu and Zhang, Hang and Qian, Ming},
  journal={arXiv preprint arXiv:2608.27529},
  year={2026},
  url={https://arxiv.org/abs/2608.27529},
}

@article{metrictrail,
  title={{MetricTrail: Revisiting the Power of Metric Depth and Local Optimization for Long-Sequence Streaming 3D Reconstruction}},
  author={Gao, Jingnan and Huang, Jiahui and Elflein, Sven and Zheng, Jianhao and Ke, Bingxin and Yang, Xiaokang and Yan, Yichao and Leal-Taix{\'e}, Laura and Zhou, Qunjie and Ren, Jiawei and Huang, Shengyu},
  journal={arXiv preprint arXiv:2611.07555},
  year={2026},
  url={https://arxiv.org/abs/2611.07555},
}

@article{scalix,
  title={{Scalix: Uncertainty-Aware Scale-Consistent Monocular SLAM}},
  author={Barbas Laina, Sebastian and Zhang, Tianyi and Petropoulakis, Panagiotis and Schaefer, Simon and Boche, Simon and Jung, Jaehyung and Le Gentil, Cedric and Leutenegger, Stefan},
  journal={arXiv preprint arXiv:2608.17553},
  year={2026},
  url={https://arxiv.org/abs/2608.17553},
}

@inproceedings{sce,
  title={{SCE-SLAM: Scale-Consistent Monocular SLAM via Scene Coordinate Embeddings}},
  author={Wu, Yuchen and Li, Jiahe and Yu, Xiaohan and Yu, Lina and Zheng, Jin and Bai, Xiao},
  booktitle={Proceedings of the IEEE/CVF Conference on Computer Vision and Pattern Recognition},
  year={2026},
  pages={7480--7490},
  url={https://openaccess.thecvf.com/content/CVPR2026/html/Wu_SCE-SLAM_Scale-Consistent_Monocular_SLAM_via_Scene_Coordinate_Embeddings_CVPR_2026_paper.html},
}

@inproceedings{s3po,
  title={{Outdoor Monocular SLAM with Global Scale-Consistent 3D Gaussian Pointmaps}},
  author={Cheng, Chong and Yu, Sicheng and Wang, Zijian and Zhou, Yifan and Wang, Hao},
  booktitle={Proceedings of the IEEE/CVF International Conference on Computer Vision},
  year={2025},
  pages={26035--26044},
  url={https://openaccess.thecvf.com/content/ICCV2025/html/Cheng_Outdoor_Monocular_SLAM_with_Global_Scale-Consistent_3D_Gaussian_Pointmaps_ICCV_2025_paper.html},
}

@article{m3,
  title={{$M^3$: Dense Matching Meets Multi-View Foundation Models for Monocular Gaussian Splatting SLAM}},
  author={Ren, Kerui and Li, Guanghao and Jiang, Changjian and Xu, Yingxiang and Lu, Tao and Xu, Linning and Dong, Junting and Pang, Jiangmiao and Yu, Mulin and Dai, Bo},
  journal={arXiv preprint arXiv:2603.16844},
  year={2026},
  url={https://arxiv.org/abs/2603.16844},
}

@article{map2slam,
  title={{Map2SLAM: From Streaming Map Prediction to Real-Time SLAM}},
  author={Gao, Jian and Chen, Lin-Zhuo and Chen, Yihang and Chen, Jiagang and Dong, Jiacheng and Cao, Xun and Xue, Nan and Xu, Yinghao and Yao, Yao},
  journal={arXiv preprint arXiv:2611.11169},
  year={2026},
  url={https://arxiv.org/abs/2611.11169},
}

@article{dashslam,
  title={{DASH-SLAM: Calibration-Free Metric Monocular SLAM via Depth Scale Propagation}},
  author={Ribas, Otavio and Panerati, Jacopo and Lajoie, Pierre-Yves},
  journal={arXiv preprint arXiv:2611.10239},
  year={2026},
  url={https://arxiv.org/abs/2611.10239},
}

@inproceedings{vggtalign,
  title={{VGGT-Align: Bridging Local Reconstruction and Global Consistency for Long-Sequence 3D Reconstruction}},
  author={Zhang, Wei and Wu, Yihang and Li, Songhua and Wang, Qi},
  booktitle={Proceedings of the 34th ACM International Conference on Multimedia},
  year={2026},
  doi={10.1145/3767308.3836543},
  url={https://arxiv.org/abs/2608.15260},
}

@article{rootanchor,
  title={{Scale Anchoring via Implicit Semantics and Sequence-Consistent Loop Closure for VGGT-Based SLAM}},
  author={Jin, Ziyi and Yu, Kangjin and Wang, Beichen and Jiang, Can and Xia, Zhongpu and Xu, Jie},
  journal={arXiv preprint arXiv:2611.06308},
  year={2026},
  url={https://arxiv.org/abs/2611.06308},
}

@article{vggtslam2,
  title={{VGGT-SLAM 2.0: Real-time Dense Feed-forward Scene Reconstruction}},
  author={Maggio, Dominic and Carlone, Luca},
  journal={arXiv preprint arXiv:2601.19887},
  year={2026},
  url={https://arxiv.org/abs/2601.19887},
}

@inproceedings{pi3mosslam,
  title={{Dynamic Visual SLAM using a General 3D Prior}},
  author={Zhong, Xingguang and Jin, Liren and Popovi{\'c}, Marija and Behley, Jens and Stachniss, Cyrill},
  booktitle={Proceedings of the IEEE/CVF Conference on Computer Vision and Pattern Recognition},
  year={2026},
  url={https://openaccess.thecvf.com/content/CVPR2026/html/Zhong_Dynamic_Visual_SLAM_using_a_General_3D_Prior_CVPR_2026_paper.html},
  pages={21805--21815},
}

@inproceedings{occupancy,
  title={{Occupancy Networks: Learning 3D Reconstruction in Function Space}},
  author={Mescheder, Lars and Oechsle, Michael and Niemeyer, Michael and Nowozin, Sebastian and Geiger, Andreas},
  booktitle={Proceedings of the IEEE/CVF Conference on Computer Vision and Pattern Recognition},
  year={2019},
  pages={4460--4470},
  url={https://openaccess.thecvf.com/content_CVPR_2019/html/Mescheder_Occupancy_Networks_Learning_3D_Reconstruction_in_Function_Space_CVPR_2019_paper.html},
}

@article{tanksandtemples,
  title={{Tanks and Temples: Benchmarking Large-Scale Scene Reconstruction}},
  author={Knapitsch, Arno and Park, Jaesik and Zhou, Qian-Yi and Koltun, Vladlen},
  journal={ACM Transactions on Graphics},
  volume={36},
  number={4},
  year={2017},
  url={https://tanksandtemples.org/},
}

@inproceedings{dpvslam,
  title={{Deep Patch Visual SLAM}},
  author={Lipson, Lahav and Teed, Zachary and Deng, Jia},
  booktitle={European Conference on Computer Vision},
  year={2024},
  url={https://www.ecva.net/papers/eccv_2024/papers_ECCV/html/272_ECCV_2024_paper.php},
}

@book{hartley2004,
  title={{Multiple View Geometry in Computer Vision}},
  author={Hartley, Richard and Zisserman, Andrew},
  edition={Second},
  publisher={Cambridge University Press},
  year={2004},
  isbn={9780521540513},
  url={https://www.robots.ox.ac.uk/~vgg/hzbook/},
}
